\pdfoutput=1
\documentclass[10pt,a4paper]{article}

\usepackage[T1]{fontenc}
\usepackage[utf8]{inputenc}
\usepackage{newtxtext,newtxmath}
\usepackage{microtype}

\usepackage[top=2.3cm,bottom=2.3cm,left=2.2cm,right=2.2cm]{geometry}
\usepackage{titlesec}
\usepackage{graphicx}
\usepackage{subcaption}
\usepackage{booktabs,multirow,tabularx,array,threeparttable,makecell}
\usepackage{xcolor}
\usepackage{listings}
\usepackage{enumitem}
\usepackage[numbers,sort&compress]{natbib}
\usepackage[hidelinks,bookmarksnumbered=true]{hyperref}

\graphicspath{{figures/}}

\titleformat{\section}{\large\bfseries}{\thesection}{0.75em}{}
\titleformat{\subsection}{\normalsize\bfseries}{\thesubsection}{0.6em}{}
\titleformat{\subsubsection}{\normalsize\itshape\bfseries}{\thesubsubsection}{0.5em}{}

\titlespacing*{\section}{0pt}{1.6ex plus 0.4ex minus 0.2ex}{0.75ex plus 0.2ex}
\titlespacing*{\subsection}{0pt}{1.2ex plus 0.3ex minus 0.2ex}{0.5ex plus 0.1ex}
\titlespacing*{\subsubsection}{0pt}{0.9ex plus 0.2ex}{0.35ex}

\setlist[itemize]{leftmargin=1.5em, itemsep=0.22em, parsep=0.1em, topsep=0.35em}
\setlist[enumerate]{leftmargin=1.7em, itemsep=0.22em, parsep=0.1em, topsep=0.35em}

\newcolumntype{L}[1]{>{\raggedright\arraybackslash}p{#1}}
\newcolumntype{C}[1]{>{\centering\arraybackslash}p{#1}}
\newcolumntype{R}[1]{>{\raggedleft\arraybackslash}p{#1}}
\newcolumntype{Y}{>{\raggedright\arraybackslash}X}

\newcommand\blfootnote[1]{%
  \begingroup
  \renewcommand\thefootnote{}\footnote{#1}%
  \addtocounter{footnote}{-1}%
  \endgroup
}

\begin{document}

\begin{center}
  {\LARGE\bfseries
    TABS: A Dual-Track Training Algorithm Benchmark Suite\\across Classical and Foundation Models
  }\\[0.9em]
  {\normalsize
    Da Chang$^{*}$\quad Cheng Chen$^{*}$\quad Chunhao Han$^{*}$\quad Yaoshuai Ma$^{*}$\quad Qiankun Shi$^{*}$\\[0.25em]
    Lvgang Zhang$^{*}$\quad Huigan Zheng$^{*}$\quad Yongxiang Liu$^{*,\dagger}$\quad Pengxiang Xu$^{*,\dagger}$\quad Shixun Zhang$^{*,\dagger}$
  }\\[0.4em]
  {\small
    Peng Cheng Laboratory
  }\\[0.30em]
  {\small
    December 2026 \quad $\cdot$ \quad Code Repository: \url{https://github.com/rd-rdm/TABS}
  }
\end{center}
\blfootnote{$^{*}$ All authors contributed equally (listed alphabetically by surname, with corresponding authors placed last).\quad $^{\dagger}$ Corresponding authors.}

\vspace{0.4em}
\begin{center}
  {\normalsize\bfseries Abstract}
\end{center}
\begin{quote}\small
The choice of optimization algorithm and its hyperparameter configuration directly affect the convergence rate, training cost, and final model quality of deep neural networks. Existing training algorithm benchmarks primarily focus on small- to medium-scale supervised workloads within a single GPU software ecosystem, leaving foundation-model pretraining and baseline evaluations on heterogeneous Ascend NPU clusters largely underexplored. To bridge this gap, we introduce and open-source \textbf{TABS} (Training Algorithm Benchmark Suite), an 11-task dual-track benchmark covering the \textbf{Classical Model Track} (6 interdisciplinary tasks: ResNet-50, ViT-B/32, Transformer machine translation, Conformer speech recognition, GCN molecular property prediction, and crystal-graph materials property regression) and the \textbf{Foundation Model Track} (5 foundation-model tasks: Qwen3 pretraining with 1.7B/30B-A3B scaling experiments, Qwen2 MoE 7B-A1.5B, CodeParrot code pretraining, Stable Diffusion v2 text-to-image generation, and Qwen2-VL-2B vision-language alignment). Under a unified evaluation protocol that separates fixed benchmark boundaries from the replaceable optimizer space, TABS combines \textbf{Time-to-Target} and \textbf{Fixed-Budget} evaluation modes and reports relative time scores normalized by the fastest qualifying run separately within each track and timing scope.

On Huawei Ascend 910C NPU clusters scaling from a single card to 64-card distributed parallelism, we benchmark seven reference optimization families (AdamW, NAdamW, NAG, and SGDM in the Classical Track; Muon variants, AdamW, LAMB, and SignSGD in the Foundation Track). Three empirical findings stand out: \textbf{(1) Sensitivity of optimizer rankings to evaluation criteria}---across five comparable pure-training tasks in the Classical Track, AdamW and NAdamW achieve mean relative time scores of 96.94 and 73.52, respectively; on ResNet-50, adaptive methods reach $\text{Top-1}\ge 65.60\%$ sooner (NAdamW in 24,022\,s), whereas only SGDM and NAG satisfy the joint high threshold ($\text{Top-1}\ge 76\%$ and $\text{Top-5}\ge 93\%$) within 90 epochs (77.193\% vs.\ 74.906\% final Top-1); on Matbench formation energy, AdamW reaches the target threshold earliest (74.1\,s median) while NAdamW achieves a lower test MAE (0.0331 vs.\ 0.0333\,eV/atom). \textbf{(2) Step-efficiency vs.\ per-step wall-time tradeoff}---across two comparable pure-training tasks in the Foundation Track, the Muon family attains a mean relative time score of 96.32 compared with 82.29 for AdamW; on Qwen2 MoE, Muon reaches validation loss $\le 2.90$ in fewer steps than AdamW (2,500 vs.\ 3,000 steps) but incurs 29.3\% higher step time (5.485 vs.\ 4.242\,s), resulting in longer time to target (13,743 vs.\ 12,731\,s); on Stable Diffusion v2, a 7.6\% per-step overhead is offset by saving 2,000 steps, reducing time to joint convergence by 35.4\% (6,231 vs.\ 9,649\,s). \textbf{(3) Hyperparameter sensitivity and multi-seed variance}---adaptive methods exhibit narrower runtime variance across the WMT18 grid sweep, 3,200 single-factor sweeps on Matbench record 41 numerical divergences (1.28\%), and paired-seed runs on Qwen2-VL-2B show lower cross-seed standard deviation for Muon and LAMB than for AdamW. All reference implementations, configurations, and offline verification scripts are publicly released.

\vspace{0.4em}
\noindent\textbf{Keywords:} Training Optimization Algorithms; Benchmark Suite; Foundation Models; Time-to-Target; Fixed-Budget Evaluation; Ascend NPU
\end{quote}
\vspace{0.4em}

\section{Introduction}
\label{sec:intro}

Training optimization algorithms are a central component of deep neural network optimization, directly governing the compute cost required to reach target quality, distributed scaling efficiency, and final model performance. Over the past decade, deep learning optimizers have progressed from classical first-order momentum methods---such as stochastic gradient descent with momentum (SGDM)~\cite{polyak1964heavyball} and Nesterov accelerated gradient (NAG)~\cite{nesterov1983nag}---to per-parameter adaptive moment methods such as AdamW~\cite{loshchilov2019adamw} and NAdamW~\cite{dozat2016nadam}. With the emergence of large-scale foundation models, specialized methods tailored to hidden-layer matrix structure and large-batch distributed training have been introduced and adopted in pretraining pipelines, including layer-wise trust-region scaling in LAMB~\cite{you2020lamb}, sign-based updates in SignSGD~\cite{bernstein2018signsgd}, and Newton--Schulz matrix orthogonalization in the Muon family~\cite{jordan2024muon}.

In empirical benchmarking, existing suites still exhibit three practical limitations:
\begin{enumerate}
  \item \textbf{Limited coverage of model scales and modern architectures.} Early systematic optimizer suites such as DeepOBS~\cite{schneider2019deepobs} primarily evaluate small- to medium-scale supervised workloads such as MNIST and CIFAR. While AlgoPerf~\cite{dahl2023algoperf} spans image classification, machine translation, speech recognition, and graph prediction at medium scale, it does not include dense large language model (LLM) pretraining, sparse mixture-of-experts (MoE) architectures, code pretraining, text-to-image latent diffusion, vision-language multimodal alignment, or high-throughput crystalline materials simulation.
  \item \textbf{Insufficient joint reporting of step efficiency and per-step wall time.} Optimizer evaluations frequently compare training or validation loss at equal update steps or token counts. On multi-card and multi-node clusters, however, additional matrix computations (such as iterative orthogonalization) or collective communication overhead increase per-step wall-clock latency, meaning that step-level rankings can diverge from true wall-time cost.
  \item \textbf{Metric sensitivity and lack of heterogeneous NPU baselines.} Optimizer rankings can shift substantially across target thresholds, evaluation metrics (e.g., validation loss vs.\ downstream task error, or MAE vs.\ RMSE), and evaluation modes (fixed-step endpoints vs.\ time-to-target). Moreover, existing benchmarks focus almost exclusively on GPU ecosystems, leaving a lack of standardized baselines on Huawei Ascend NPU clusters with the CANN, HCCL, and MindSpeed software stack.
\end{enumerate}

To address these gaps, we present and open-source \textbf{TABS} (Training Algorithm Benchmark Suite), a dual-track benchmark spanning classical interdisciplinary workloads and modern foundation models (Figure~\ref{fig:tabs_arch}). TABS emphasizes representative task coverage across foundation models and scientific computing, explicit timing and evaluation boundaries, joint step-vs.-wall-time analysis, and reproducible open-source artifacts. Our main contributions are summarized as follows:

\begin{figure}[!htbp]
  \centering
  \includegraphics[width=0.99\textwidth]{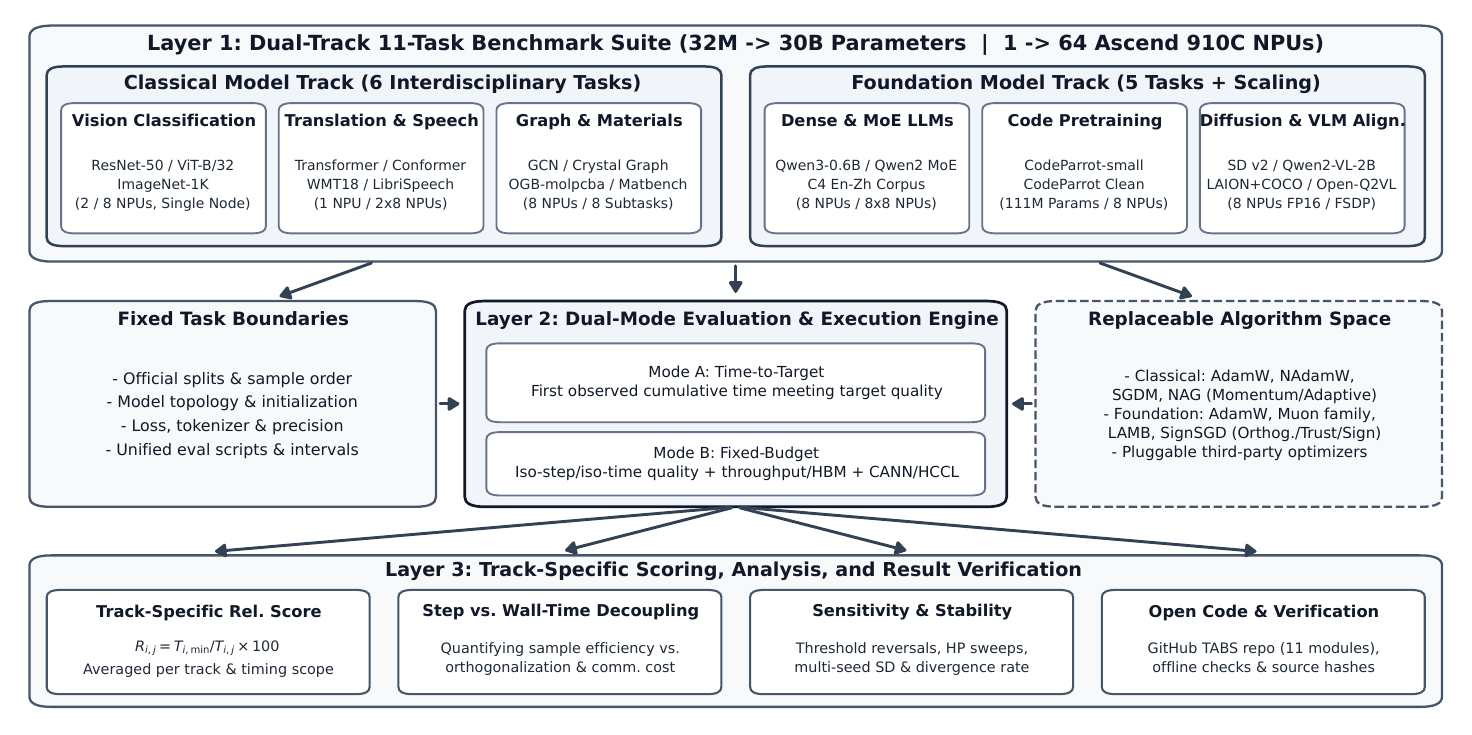}
  \caption{Three-layer architecture of the TABS dual-track training algorithm benchmark suite. Layer~1 organizes 11 tasks across the Classical Model Track (6 tasks) and Foundation Model Track (5 tasks plus scaling experiments); Layer~2 separates fixed task boundaries from the replaceable optimizer space under Time-to-Target and Fixed-Budget execution on Ascend 910C NPU clusters; Layer~3 produces track-specific relative time scores, step-vs.-wall-time tradeoff analyses, stability statistics, and offline verification outputs.}
  \label{fig:tabs_arch}
\end{figure}

\begin{itemize}
  \item \textbf{A dual-track, 11-task suite spanning 32M to 30B parameters.} TABS comprises a \textbf{Classical Model Track} (6 tasks: ResNet-50 and ViT-B/32 image classification, Transformer machine translation, Conformer speech recognition, GCN molecular property prediction, and Matbench crystal property regression) and a \textbf{Foundation Model Track} (5 tasks: Qwen3 dense pretraining with scaling experiments, Qwen2 MoE 7B-A1.5B, CodeParrot-small code pretraining, Stable Diffusion v2 text-to-image generation, and Qwen2-VL-2B vision-language alignment), running from single-NPU jobs up to 8-node 64-NPU distributed training.
  \item \textbf{A dual-mode evaluation protocol with explicit timing scopes.} TABS pairs \emph{Time-to-Target} evaluation for tasks with well-defined quality thresholds and \emph{Fixed-Budget} evaluation for compute-intensive pretraining workloads. Pure-training vs.\ validation-inclusive timing scopes are tracked explicitly, and normalized relative time scores are aggregated separately within each track over comparable tasks.
  \item \textbf{Multi-dimensional empirical baselines on Ascend 910C NPU clusters.} We benchmark seven optimizer families across all 11 workloads under a unified reporting framework, quantifying threshold-induced ranking reversals (ResNet-50), step-efficiency vs.\ per-step cost tradeoffs (Qwen2 MoE and Stable Diffusion v2), hyperparameter sensitivity (WMT18), and multi-seed variance (Qwen2-VL-2B and Matbench).
  \item \textbf{Open-source reference implementations and offline verification scripts.} All 11 task modules, hyperparameter configurations, experiment logs, and standalone verification scripts are released on GitHub (\url{https://github.com/rd-rdm/TABS}) to support direct reproduction and result auditing.
\end{itemize}
\section{Related Benchmarks and Positioning of TABS}
\label{sec:related}

Benchmarking research for deep learning training spans system-level throughput suites, small-scale optimizer testbeds, and cross-task algorithmic protocols. Below we review four representative benchmark families and summarize the positioning of TABS in Table~\ref{tab:benchmark_cmp}.

\subsection{Survey of Representative Training Benchmarks}

\paragraph{System- and hardware-oriented benchmarking: MLPerf Training.}
MLPerf Training~\cite{mattson2020mlperf}, coordinated by MLCommons, evaluates the end-to-end training speed of hardware platforms and distributed software stacks. Because participants are permitted to co-optimize low-level kernels, communication schedules, and optimizer implementations provided mathematical equivalence or convergence rules are respected, MLPerf measures whole-system time-to-train rather than isolating optimizer convergence behavior under fixed models and training scripts.

\paragraph{Small-scale optimizer testbeds: DeepOBS and Benchopt.}
DeepOBS~\cite{schneider2019deepobs} provides standardized test problems and hyperparameter tuning baselines for deep learning optimizers, primarily covering lightweight workloads such as MNIST, Fashion-MNIST, CIFAR-10/100, and small character language models rather than distributed large-batch foundation-model pretraining. Benchopt~\cite{moreau2022benchopt} offers a modular solver abstraction and cross-platform runner for statistical learning, sparse optimization, and numerical solvers.

\paragraph{Medium-scale algorithmic benchmarking: AlgoPerf.}
AlgoPerf~\cite{dahl2023algoperf}, developed by the MLCommons Algorithms Working Group, fixes model architectures, data splits, and loss functions across eight medium-scale vision, speech, translation, and graph workloads on fixed $8\times\text{V100}$ GPU hardware, using external and self-tuning tracks, randomized workload variants, and Dolan--Mor\'e performance profile integrals. In comparison, TABS extends coverage to LLM pretraining, sparse MoE models, latent diffusion, multimodal alignment, and materials property regression, and provides both Time-to-Target and Fixed-Budget benchmarks on Ascend 910C NPU clusters.

\paragraph{Domain benchmarks in scientific ML: OGB and Matbench.}
Open Graph Benchmark (OGB)~\cite{hu2020ogb} and Matbench~\cite{dunn2020matbench} establish canonical datasets, splits, and domain metrics for graph learning and materials science. However, their primary focus is model architecture and representation evaluation rather than unified cross-domain optimizer timing protocols, throughput comparisons, or foundation-model baselines.

\subsection{Positioning of TABS}

Table~\ref{tab:benchmark_cmp} contrasts TABS with prior benchmarks across evaluation targets, workload coverage, scoring rules, and hardware ecosystems.

\begin{table}[!htbp]
  \centering
  \caption{Comparison of TABS with representative training benchmarks across core design dimensions}
  \label{tab:benchmark_cmp}
  \footnotesize
  \setlength{\tabcolsep}{4pt}
  \renewcommand{\arraystretch}{1.16}
  \begin{tabularx}{\textwidth}{@{}L{2.35cm}L{2.15cm}L{2.4cm}L{2.35cm}L{2.15cm}Y@{}}
    \toprule
    \textbf{Benchmark} & \textbf{Primary Target} & \textbf{LLM / VLM / AI4S} & \textbf{Evaluation \& Scoring} & \textbf{Hardware Ecosystem} & \textbf{Protocol Scope \& Features} \\
    \midrule
    MLPerf Training~\cite{mattson2020mlperf} & System \& hardware throughput & Includes diffusion and LLMs & Time-to-target (co-design allowed) & NVIDIA GPU / TPU & Industry system benchmark; does not isolate optimizers \\
    DeepOBS~\cite{schneider2019deepobs} & Small-scale optimizers & No LLMs or multimodal tasks & Fixed-budget metrics \& tuning curves & Single GPU & Lightweight academic suite for small single-node tasks \\
    Benchopt~\cite{moreau2022benchopt} & Numerical opt.\ solvers & No foundation models & Precision-time performance profiles & CPU / single GPU & Solver benchmark framework for statistical \& numerical opt. \\
    AlgoPerf~\cite{dahl2023algoperf} & Medium-scale training algos & No LLM / MoE / diffusion / VLM / Matbench & Time-to-target + profile area score & $8\times$V100 GPU & Dual tuning tracks with randomized workload variants \\
    \midrule
    \textbf{TABS (Ours)} & \textbf{Cross-scale optimizers \& dynamics} & \textbf{Full coverage (Qwen3/\allowbreak MoE/\allowbreak SDv2/\allowbreak VLM/\allowbreak Matbench)} & \textbf{Dual-mode (Time-to-Target + Fixed-Budget) \& track-specific scores} & \textbf{Huawei Ascend 910C NPU (1--64 cards)} & \textbf{Dual-track open benchmark with step/time analysis \& verification} \\
    \bottomrule
  \end{tabularx}
\end{table}

In summary, TABS is built around three design choices: (1) broad modality and scale coverage uniting classical vision, speech, translation, and graph tasks with dense LLMs, sparse MoE, code models, diffusion, vision-language alignment, and materials regression; (2) a dual-mode evaluation scheme pairing Time-to-Target with Fixed-Budget comparisons and multi-threshold diagnostics; and (3) end-to-end reference implementations and empirical baselines on Huawei Ascend 910C NPU clusters running CANN, HCCL, and MindSpeed.
\section{Dual-Track Task Suite Design}
\label{sec:tasks}

To evaluate training algorithms without overfitting to a narrow model family or data modality, TABS selects workloads according to four criteria: \textbf{(1) Modality and structural diversity}, spanning image classification, neural machine translation, automatic speech recognition, molecular and crystalline graph learning, text-to-image diffusion, and multimodal alignment; \textbf{(2) Parameter and compute scaling}, covering 32.3M to 30B parameters (including MoE scaling) across single-NPU jobs up to 8-node 64-NPU clusters; \textbf{(3) Diversity of optimization dynamics}, encompassing high-curvature residual convolutions, heterogeneous gradient scales across self-attention and normalization layers, sparse expert routing, and long-context autoregressive objectives; and \textbf{(4) Open reproducibility}, grounding every dataset split, graph construction pipeline, and model definition in public benchmarks and open repositories.

Accordingly, TABS is organized into the \textbf{Classical Model Track} (6 interdisciplinary tasks) and the \textbf{Foundation Model Track} (5 foundation-model tasks), totaling 11 benchmark workloads as summarized in Table~\ref{tab:tasks_overview}.

\begin{table}[!htbp]
  \centering
  \caption{Overview of the 11 benchmark tasks in TABS (all executed on Huawei Ascend 910C NPU clusters; $\uparrow$ higher is better, $\downarrow$ lower is better)}
  \label{tab:tasks_overview}
  \scriptsize
  \setlength{\tabcolsep}{3.5pt}
  \renewcommand{\arraystretch}{1.16}
  \begin{tabularx}{\textwidth}{@{}C{1.35cm}L{2.0cm}L{2.15cm}L{2.45cm}L{1.15cm}L{2.95cm}Y@{}}
    \toprule
    \textbf{Track} & \textbf{Task} & \textbf{Dataset} & \textbf{Model} & \textbf{Loss} & \textbf{Core Metric \& Mode} & \textbf{Parallelism} \\
    \midrule
    \multirow{6}{=}{\centering Classical\\Model\\Track}
      & Image Classif.\ (CNN) & ImageNet-1K & ResNet-50 & CE & Top-1 $\uparrow$ (Time to 65.60\%; joint 76\%/93\%) & 1$\times$2 NPUs \\
      & Image Classif.\ (ViT) & ImageNet-1K & ViT-B/32 & CE & Top-1 $\uparrow$ (Pure-train time to 65.19\%; 300/500 ep.) & 1$\times$8 NPUs \\
      & Machine Translation & WMT 2018 En-Zh & Transformer (6+6) & CE & Val BLEU $\uparrow$ (Time to BLEU $\ge 25$) & 1 NPU \\
      & Speech Recognition & LibriSpeech 960\,h & Conformer-CTC (32.3M) & CTC & test-clean WER $\downarrow$ (Pure-train time to $\le 5.00\%$) & 2$\times$8 (16 NPUs) \\
      & Molecular Prediction & ogbg-molpcba & 10-layer GCN & BCE & Val AP $\uparrow$ (Pure-train time to $\ge 0.268729$) & 1$\times$8 NPUs \\
      & Materials Property & Matbench (8 tasks) & Gated Crystal Graph & MSE & Form.\ Energy Val MAE $\downarrow$ ($\le 0.10$\,eV/atom) & 1$\times$8 (1/task) \\
    \midrule
    \multirow{5}{=}{\centering Foundation\\Model\\Track}
      & Dense LLM Pretrain & C4 (En+Zh) & Qwen3-0.6B$^{\dagger}$ & CE & LM Loss $\downarrow$ (Iso-time 7.28\,h; 7k test $\le 3.0$) & 1$\times$8 NPUs \\
      & Sparse MoE Pretrain & C4 (494 shards) & Qwen2 MoE 7B-A1.5B & CE & Val Loss $\downarrow$ (4,769-step quality \& time to $\le 2.90$) & 8$\times$8 (64 NPUs) \\
      & Code LLM Pretrain & CodeParrot Clean & CodeParrot-small (111M) & CE & Val Loss $\downarrow$ (27,436-step full val mean) & 1$\times$8 NPUs \\
      & Text-to-Image Diff. & LAION-400M / COCO & Stable Diffusion v2 & MSE & FID $\downarrow$ \& CLIP $\uparrow$ ($\text{FID}\le 90$ \& $\text{CLIP}\ge 0.15$) & 1$\times$8 NPUs \\
      & Multimodal Align. & Open-Qwen2VL & Qwen2-VL-2B (Stage 1) & CE & Val CE $\downarrow$ (100k-step 3-seed mean \& $\Delta L$) & 1$\times$8 (FSDP) \\
    \bottomrule
  \end{tabularx}
  \begin{tablenotes}
    \footnotesize
    \item $^{\dagger}$ The Foundation Model Track additionally includes Qwen3-1.7B (64 NPUs, 16,213 steps) and Qwen3-30B-A3B MoE scaling experiments to examine cross-scale behavior.
  \end{tablenotes}
\end{table}

\subsection{Classical Model Track (6 Interdisciplinary Tasks)}

The Classical Model Track spans computer vision, sequence modeling, and scientific graph learning to measure convergence speed, final accuracy limits, and hyperparameter robustness across established architectures:

\begin{itemize}
  \item \textbf{Computer Vision (ResNet-50 and ViT-B/32).} Both tasks use ImageNet-1K (1,281,167 training images and 50,000 validation images across 1,000 classes)~\cite{deng2009imagenet} to compare optimizers across convolutional and attention inductive biases. ResNet-50~\cite{he2016resnet} uses four residual stages with bottleneck blocks (global batch size 256) and evaluates convergence dynamics under both a low baseline threshold ($\text{Top-1}\ge 65.60\%$) and a high joint threshold ($\text{Top-1}\ge 76\%$ and $\text{Top-5}\ge 93\%$). ViT-B/32~\cite{dosovitskiy2021vit} partitions $224\times 224$ images into $32\times 32$ patches fed to a 12-layer encoder (global batch size 4,096 with CutMix and random erasing), measuring pure training time to reach $\text{Top-1}\ge 65.19\%$.
  \item \textbf{Machine Translation and Speech Recognition (Transformer and Conformer).} Machine translation trains a 6+6 encoder--decoder Transformer~\cite{vaswani2017attention} on the WMT 2018~\cite{bojar2018wmt} English-to-Chinese news corpus (32,000 bilingual SentencePiece BPE tokens, label smoothing, beam width 3). Horizontal time-to-target scoring uses validation $\text{sacreBLEU}\ge 25$ (with an initial design reference of 26), accompanied by a $3\times 3$ batch-size and momentum/$\beta_1$ sensitivity sweep. Automatic speech recognition trains a 4-layer Macaron Conformer-CTC acoustic model (32,321,792 parameters)~\cite{gulati2020conformer} on 80-dimensional log-Mel features over a filtered LibriSpeech 960\,h corpus~\cite{panayotov2015librispeech} (263,838 training, 5,348 validation, and 2,472 \texttt{test-clean} utterances totaling 44,289 reference words). Full evaluations run every 2,400\,s of pure training time with validation-WER plateau stopping (stopping after 6 consecutive full evaluations with $<0.05$ percentage-point improvement over the baseline); track scoring uses pure training time to $\texttt{test-clean}\ \text{WER}\le 5.00\%$, alongside best-validation-checkpoint test WERs.
  \item \textbf{Graph Learning and Materials Science Simulation (GCN and Crystal Graph Regression).} Molecular property prediction uses OGB \texttt{ogbg-molpcba}~\cite{hu2020ogb} (350,343 training graphs; 43,793 validation and 43,793 test graphs across 128 binary tasks) with a 10-layer bond-aware GCN (hidden dimension 512, mean pooling, global batch size 512, synchronized batch normalization), measuring pure training time to validation $\text{AP}\ge 0.268729$. Materials simulation covers all 8 crystal property tasks in Matbench v0.1~\cite{dunn2020matbench} (ranging from 636 to 132,752 structures, including formation energy, band gap, perovskite formation energy, shear/bulk moduli, phonon peaks, dielectric refractive index, and exfoliation energy) using a 3-layer gated crystal graph regressor~\cite{xie2018cgcnn}. The main campaign executes 1,600 50-epoch runs ($5\text{ folds}\times 10\text{ seeds}$, 80,000 epochs total), supplemented by 3,200 single-factor sensitivity runs; track scoring uses median pure training time to formation-energy validation $\text{MAE}\le 0.10$\,eV/atom, while all 8 tasks provide broad generalization statistics.
\end{itemize}

\subsection{Foundation Model Track (5 Tasks and Scaling Dimensions)}

The Foundation Model Track evaluates optimization algorithms across autoregressive pretraining, sparse MoE routing, code generation, diffusion synthesis, and multimodal alignment under distributed parallelism:

\begin{itemize}
  \item \textbf{Dense and Sparse MoE Language Pretraining (Qwen3 and Qwen2 MoE).} Dense LLM pretraining evaluates Qwen3-0.6B~\cite{yang2025qwen3} (28 decoder layers, GQA 16Q/8KV, RoPE, SwiGLU, QK-Norm, 151k vocabulary) on bilingual English--Chinese C4~\cite{raffel2020c4} (sequence length 2,048, global batch 1,024 sequences), including a 2,000-step iso-time comparison (7.280648\,h budget) and an independent 7,000-step batch targeting test loss $\le 3.0$. Two 64-NPU scaling experiments---\textbf{Qwen3-1.7B} (16,213 steps, sequence length 4,096) and \textbf{Qwen3-30B-A3B} (48 layers, 128 routed experts, Top-8 active)---examine cross-scale behavior. Sparse MoE pretraining trains Qwen2 MoE 7B-A1.5B~\cite{yang2024qwen2} (28 layers, hidden size 2,048, 56 routed experts + shared expert, Top-1 routing) across 494 C4 shards ($\sim$10.001B tokens, sequence length 4,096, global batch 512) on 8 nodes / 64 NPUs (TP=2/EP=4/DP=32 with All-to-All dispatch) for 4,769 steps, evaluating both fixed-step endpoint quality (validation loss and PPL) and cumulative iteration time to validation loss $\le 2.90$.
  \item \textbf{Code Language Model Pretraining (CodeParrot-small).} A 12-layer GPT-2 model (111,008,256 parameters, 32,768 vocabulary, 1,024 context)~\cite{radford2019gpt2} is trained from random initialization on CodeParrot Clean after SHA-256 cross-shard deduplication, credential filtering, and repository-hash splitting (5,328,190 documents, 14.453B total tokens; fixed full validation set of 66,637 contexts totaling 68,236,288 target tokens). All four optimizers share paired seed \texttt{20260906}, identical data ordering, and a 27,436-step budget (28.769B target tokens), comparing full validation loss, peak HBM memory, and wall-clock runtime.
  \item \textbf{Text-to-Image Diffusion (Stable Diffusion v2).} Following the MLCommons MLPerf reference setup~\cite{mattson2020mlperf,rombach2022ldm} (frozen OpenCLIP ViT-H/14 text encoder and VAE, training the $\sim$865M-parameter latent U-Net), models are trained on $\sim$6.5M LAION-400M-filtered image-text pairs with global batch size 512 ($16\times 4$ accumulation). Every 1,000 steps, 30,000 prompts from the MS-COCO 2014 validation subset are evaluated for cumulative pure training time to jointly achieve $\text{FID}\le 90$ and $\text{CLIP Score}\ge 0.15$.
  \item \textbf{Vision-Language Alignment (Qwen2-VL-2B).} Stage-1 multimodal alignment~\cite{wang2024qwen2vl} updates only the vision encoder (via MindSpeed custom FSDP) while fixing zero learning-rate multipliers on the projector and language decoder. Using a fixed 196,608-image reservoir-sampled pool and 512 fixed validation examples, each optimizer runs 100,000 steps across three paired seeds (42, 43, 44; global batch 64, $224\times 224$ resolution, sequence length 2,048), reporting final validation cross-entropy mean and standard deviation, zero-image ablation gap $\Delta L = L_{\text{zero}} - L_{\text{real}}$, and median step latency.
\end{itemize}
\section{Evaluation Protocol and Scoring Rules}
\label{sec:protocol}

To ensure fair cross-optimizer comparisons within each workload, TABS defines a structured protocol separating fixed benchmark components from the replaceable optimizer space, dual evaluation modes, explicit timing boundaries, and track-isolated scoring rules.

\subsection{Fixed Boundaries and Replaceable Algorithm Space}

Every within-task comparison adheres to strict \textbf{boundary isolation}:
\begin{itemize}
  \item \textbf{Fixed benchmark components:} Within a given task, dataset splits (train/validation/test), tokenizers and vocabularies, sample ordering and data augmentation, model topology and weight initialization scheme, loss function, numerical precision settings, and official evaluation scripts remain strictly fixed.
  \item \textbf{Replaceable algorithm space:} Evaluated algorithms may modify parameter update rules, momentum and moment estimation schemes, layer-wise or matrix-level scaling (such as trust ratios or Newton--Schulz orthogonalization), learning-rate warmup/decay schedules, decoupled weight decay, and gradient clipping, without altering batch-unrelated data ordering or evaluation frequency.
\end{itemize}

\subsection{Dual Evaluation Modes and Timing Boundaries}

Because classical workloads and foundation-model pretraining differ substantially in compute cost and convergence profiles, TABS supports two complementary evaluation modes:
\begin{enumerate}
  \item \textbf{Mode A: Time-to-Target.} Applied to workloads with established quality targets (ResNet-50, ViT-B/32, WMT18 En-Zh, Conformer ASR, GCN, Matbench formation energy, Qwen2 MoE equal-quality analysis, and Stable Diffusion v2). Under a fixed validation set and evaluation cadence, the target time $T_{i,j}$ is recorded as the cumulative time of the \textbf{first actual observation} meeting the threshold.
  \item \textbf{Mode B: Fixed-Budget Evaluation.} Applied to compute-intensive pretraining and multimodal alignment workloads (Qwen3-0.6B iso-time runs, Qwen2 MoE 4,769-step endpoint, CodeParrot 27,436 steps, and Qwen2-VL 100,000 steps). Runs match exact update steps (and tokens processed) or cumulative iteration time, comparing endpoint validation/test quality alongside per-step latency, throughput, and peak HBM usage.
\end{enumerate}

TABS explicitly distinguishes between \textbf{pure training time} (accumulating forward, backward, and optimizer update steps while excluding data preprocessing, checkpoint I/O, and evaluation) and \textbf{validation-inclusive time} (e.g., per-epoch training plus translation BLEU evaluation), following the classification rules in Table~\ref{tab:timing_rules}. For tasks with a maximum runtime cap, the reference cap is typically set to $3\times$ the runtime of the second-best converging baseline; fixed-budget and plateau-stopped workloads follow their predetermined budgets.

\begin{table}[!htbp]
  \centering
  \caption{Classification of raw experimental logs and timing scope conventions in TABS}
  \label{tab:timing_rules}
  \small
  \renewcommand{\arraystretch}{1.16}
  \begin{tabularx}{\textwidth}{@{}L{2.6cm}L{5.1cm}Y@{}}
    \toprule
    \textbf{Record Type} & \textbf{Data Condition} & \textbf{TABS Statistical Convention} \\
    \midrule
    Time-to-Target & Quality metrics align cleanly with cumulative elapsed time at evaluation steps & Rank by first observed target crossing; explicitly label whether validation overhead is included \\
    Fixed-Step Budget & Identical global batch size, sequence length, and total update steps within a task & Compare endpoint full validation/test quality alongside total runtime and peak memory \\
    Iso-Time Budget & Precise step timings and continuous training loss trajectories are available & Use shortest complete run duration as shared window; compare mean loss over trailing step window \\
    \bottomrule
  \end{tabularx}
\end{table}

\subsection{Scoring Formulas and Aggregation Rules}

For task $i$, when reference algorithms achieve valid target times under identical experimental settings and timing scope, let $T_{i,\min} = \min_{a \in \mathcal{A}_i} T_{i,a}$ denote the fastest qualifying runtime. The normalized relative time score of optimizer $j$ on task $i$ is defined as
\begin{equation}
  R_{i,j} = \frac{T_{i,\min}}{T_{i,j}} \in (0, 1],
  \label{eq:rel_score}
\end{equation}
which is displayed on a 0--100 scale ($R_{i,j}\times 100$) in summary tables (so the fastest run receives $100.00$, and a run taking $1.25\times$ longer receives $80.00$). Across a predefined set of $n$ tasks sharing an \textbf{identical timing scope}, the aggregate track score is the arithmetic mean:
\begin{equation}
  R_j = \frac{1}{n} \sum_{i=1}^{n} R_{i,j}.
  \label{eq:avg_score}
\end{equation}

Two aggregation rules govern cross-task reporting:
\begin{enumerate}
  \item \textbf{Track- and scope-isolated scoring.} The Classical Model Track and Foundation Model Track are scored completely independently without cross-track averaging. Within each track, pure-training time, validation-inclusive time, and fixed-budget quality metrics are reported separately; Eq.~\eqref{eq:avg_score} averages only across tasks sharing the exact same pure-training timing scope.
  \item \textbf{Non-reaching and fixed-budget entries.} Configurations that fail to reach the target threshold within budget, terminate on a plateau without crossing the target, or fail to converge receive \textbf{0.00}. Fixed-budget workloads compare endpoint quality metrics directly and are excluded from relative time score averages.
\end{enumerate}

\subsection{Reference Algorithms and Experimental Controls}

TABS V1.0 evaluates seven representative optimizer families across the two tracks (Table~\ref{tab:ref_algos}): the Classical Track compares classical non-adaptive momentum methods (SGDM, NAG) against adaptive moment methods (AdamW, NAdamW), whereas the Foundation Track pairs AdamW with three large-scale optimizer paradigms---SignSGD, LAMB, and the Muon family (grouping distributed Muon, NorMuon, and MuonEcho variants under the Muon family in summary reporting).

\begin{table}[!htbp]
  \centering
  \caption{Seven reference training algorithm families evaluated across the two tracks of TABS}
  \label{tab:ref_algos}
  \footnotesize
  \setlength{\tabcolsep}{4pt}
  \renewcommand{\arraystretch}{1.15}
  \begin{tabularx}{\textwidth}{@{}L{2.5cm}L{2.85cm}C{1.65cm}C{1.85cm}Y@{}}
    \toprule
    \textbf{Optimizer} & \textbf{Algorithm Category} & \textbf{Classical Track} & \textbf{Foundation Track} & \textbf{Core Mechanism \& Benchmark Focus} \\
    \midrule
    AdamW~\cite{loshchilov2019adamw} & Decoupled adaptive moments & $\checkmark$ & $\checkmark$ & Adaptive first/second moments with decoupled decay; cross-track anchor \\
    NAdamW~\cite{dozat2016nadam} & Nesterov adaptive moments & $\checkmark$ & --- & Incorporates Nesterov lookahead into Adam; tests early-stage acceleration \\
    NAG~\cite{nesterov1983nag} & Nesterov accelerated gradient & $\checkmark$ & --- & Non-adaptive lookahead momentum; tests late-epoch generalization limits \\
    SGDM~\cite{polyak1964heavyball} & Heavy Ball momentum & $\checkmark$ & --- & Classical momentum baseline with minimal per-step compute overhead \\
    Muon family~\cite{jordan2024muon} & Matrix orthogonalization & --- & $\checkmark$ & Newton--Schulz orthogonalization on hidden weight matrices + auxiliary updates \\
    LAMB~\cite{you2020lamb} & Layer-wise trust ratio & --- & $\checkmark$ & Tensor-norm layerwise step scaling designed for large-batch training \\
    SignSGD~\cite{bernstein2018signsgd} & Sign-based gradient & --- & $\checkmark$ & Sign update (with optional momentum); tests low-memory and LR sensitivity \\
    \bottomrule
  \end{tabularx}
\end{table}

Baseline experiments combine literature-calibrated hyperparameters with systematic sensitivity and variance controls: WMT18 conducts a 36-run $3\times 3$ batch/momentum grid, Matbench conducts 4,800 total runs (1,600 multi-fold/multi-seed runs plus 3,200 single-factor sweeps), and Qwen2-VL-2B executes 3 paired seeds with identical sample ordering. Checkpoint selection protocols are explicitly distinguished between budget endpoints (CodeParrot) and best validation checkpoints (Conformer, Matbench).
\section{Empirical Results and Analysis on Ascend NPU Clusters}
\label{sec:results}

\subsection{Testbed and Software/Hardware Environment}

All 11 benchmark workloads are evaluated under controlled settings on Huawei Ascend 910C NPU clusters equipped with 64\,GB of high-bandwidth memory (HBM) per card. Within each task, the NPU parallelism topology, driver and CANN toolkit version, PyTorch/\texttt{torch\_npu} backend, and mixed-precision policy are held strictly fixed (Table~\ref{tab:env_summary}), with HCCL used for multi-card and multi-node collectives. For foundation-model and multimodal workloads, TABS integrates MindSpeed-LLM (Megatron-Core tensor, expert, and sequence parallelism), PyTorch DDP, and MindSpeed custom fully sharded data parallelism (FSDP in \texttt{optim\_grads\_params} sharding mode), covering practical cluster scales from a single card to 8 nodes (64 NPUs).

\begin{table}[!htbp]
  \centering
  \caption{Parallelism topologies and software stacks for the 11 TABS tasks on Huawei Ascend 910C NPUs}
  \label{tab:env_summary}
  \footnotesize
  \setlength{\tabcolsep}{4pt}
  \renewcommand{\arraystretch}{1.15}
  \begin{tabularx}{\textwidth}{@{}L{3.2cm}L{3.7cm}Y@{}}
    \toprule
    \textbf{Benchmark Task} & \textbf{Parallelism Topology} & \textbf{Software Stack \& Precision Settings} \\
    \midrule
    ResNet-50 & Single-node 2 NPUs & Huawei Cloud EulerOS 2.0, PyTorch 2.1.0, Apex mixed precision \\
    ViT-B/32 & Single-node 8 NPUs & PyTorch 2.1.0, \texttt{torch\_npu} 2.1.0.post8, HCCL, Apex, global batch 4,096 \\
    Transformer En-Zh & Single NPU & Python 3.10.18, CANN 24.1.rc3, PyTorch 2.1.0 \\
    Conformer ASR & 2 nodes, 16 NPUs & Python 3.12.13, CANN 9.0.1, PyTorch 2.10.0, FP32, HCCL \\
    GCN Molecular Pred. & Single-node 8 NPUs & PyTorch 2.1.0, PyG 2.3.1, SyncBatchNorm, HCCL, per-NPU batch 64 \\
    Matbench Materials & Single-node 8 NPUs (1 NPU/job) & CANN 9.0.1, PyG 2.6.1, Matbench 0.6, BF16 mixed precision \\
    \midrule
    Qwen3-0.6B (+ scaling) & 1$\times$8 NPUs / 8$\times$8 (64 NPUs) & CANN 8.0.rc3, Transformers 4.51.0, MindSpeed-LLM \\
    Qwen2 MoE 7B-A1.5B & 8 nodes, 64 NPUs (TP2/EP4/DP32) & MindSpeed-LLM / Megatron, BF16 (FP32 master weights \& grads) \\
    CodeParrot-small & Single-node 8 NPUs & CANN 8.3, PyTorch 2.1.0 DDP, FP16 mixed precision \\
    Stable Diffusion v2 & Single-node 8 NPUs & PyTorch 2.1.0, FP16, gradient accum.\ 4 steps, global batch 512 \\
    Qwen2-VL-2B (Stage 1) & Single-node 8 NPUs (4 jobs) & MindSpeed custom FSDP (\texttt{optim\_grads\_params}), BF16, HCCL \\
    \bottomrule
  \end{tabularx}
\end{table}

\subsection{Dual-Track Leaderboards and Aggregate Patterns}

\begin{figure}[!htbp]
  \centering
  \includegraphics[width=0.99\textwidth]{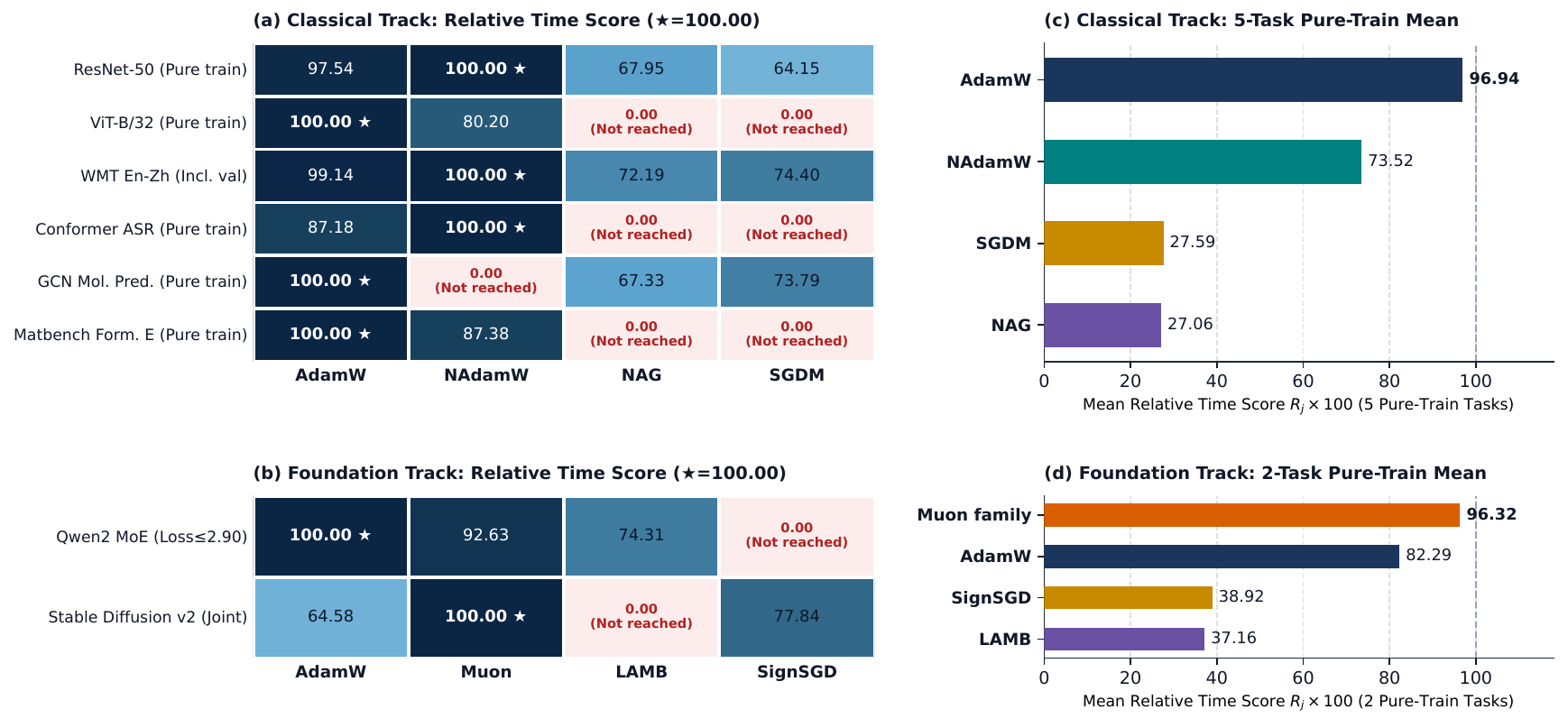}
  \caption{Relative time score matrices (left) and scope-matched track averages (right) across both tracks of TABS. (a) In the Classical Model Track, adaptive optimizers achieve shorter times to target across image classification, translation, speech, and materials regression, whereas NAdamW does not reach the AP target within 100 epochs on GCN; (b) in the Foundation Model Track, AdamW and Muon each win one Time-to-Target workload; (c) across 5 pure-training tasks in the Classical Track, AdamW and NAdamW average 96.94 and 73.52 (SGDM 27.59, NAG 27.06); (d) across 2 pure-training Time-to-Target tasks in the Foundation Track, the Muon family averages 96.32 (AdamW 82.29, SignSGD 38.92, LAMB 37.16).}
  \label{fig:leaderboard}
\end{figure}

Tables~\ref{tab:ordinary_board} and~\ref{tab:lm_board} summarize the primary results across the Classical Model Track (6 tasks) and Foundation Model Track (5 tasks), while Figure~\ref{fig:leaderboard} visualizes the per-task relative time score matrices and scope-matched track averages.

\begin{table}[!htbp]
  \centering
  \caption{Classical Model Track: primary results and relative time scores (parentheses show $R_{i,j}\times 100$)}
  \label{tab:ordinary_board}
  \scriptsize
  \setlength{\tabcolsep}{3.5pt}
  \renewcommand{\arraystretch}{1.18}
  \begin{tabularx}{\textwidth}{@{}L{2.2cm}L{3.15cm}L{2.45cm}L{2.45cm}L{2.15cm}Y@{}}
    \toprule
    \textbf{Task} & \textbf{Criterion (Timing Scope)} & \textbf{AdamW} & \textbf{NAdamW} & \textbf{NAG} & \textbf{SGDM} \\
    \midrule
    ResNet-50 & Top-1 $\ge 65.60\%$ (pure train) & 24,628.09\,s (97.54) & \textbf{24,022.12\,s (100.00)} & 35,351.47\,s (67.95) & 37,446.07\,s (64.15) \\
    ViT-B/32 & Top-1 $\ge 65.19\%$ (pure train) & \textbf{55,100\,s (100.00)} & 68,700\,s (80.20) & Not reached (0.00) & Not reached (0.00) \\
    WMT En-Zh & Val BLEU $\ge 25$ (incl.\ val) & 4.66\,h (99.14) & \textbf{4.62\,h (100.00)} & 6.40\,h (72.19) & 6.21\,h (74.40) \\
    Conformer ASR & test-clean WER $\le 5.00\%$ (pure) & 93,600.14\,s (87.18) & \textbf{81,600.05\,s (100.00)} & Not reached (0.00) & Not reached (0.00) \\
    GCN Mol.\ Pred. & Val AP $\ge 0.268729$ (pure train) & \textbf{3,686.15\,s (100.00)} & Not reached (0.00) & 5,475.03\,s (67.33) & 4,995.47\,s (73.79) \\
    Matbench Form.\ E & Val MAE $\le 0.10$\,eV/atom (median) & \textbf{74.1\,s (100.00)} & 84.8\,s (87.38) & Not reached (0.00) & Not reached (0.00) \\
    \midrule
    \multicolumn{2}{@{}l}{\textbf{Track Mean (5 pure-train tasks)}} & \textbf{96.94} & 73.52 & 27.06 & 27.59 \\
    \bottomrule
  \end{tabularx}
  \begin{tablenotes}
    \footnotesize
    \item Notes: Bold indicates the best entry per row. The 5-task mean uses Eq.~\eqref{eq:avg_score} across pure-training tasks (ResNet-50, ViT-B/32, Conformer ASR, GCN, and Matbench formation energy). In ViT-B/32, AdamW and NAdamW cross 65.19\% around epochs 102 and 119, respectively. In Conformer ASR, the $\text{WER}\le 5.00\%$ target reflects the second-place achievable level on this testbed (NAG and SGDM plateau at 7.91\% and 8.52\%). WMT En-Zh includes validation overhead (shared hyperparameters: LR 0.0001, momentum/$\beta_1=0.9$, batch 32) and is reported separately without entering the pure-train mean. Runs failing to cross the threshold within budget or plateauing early score 0.00.
  \end{tablenotes}
\end{table}

\begin{table}[!htbp]
  \centering
  \caption{Foundation Model Track: primary quality results and comparable Time-to-Target relative scores}
  \label{tab:lm_board}
  \scriptsize
  \setlength{\tabcolsep}{3.5pt}
  \renewcommand{\arraystretch}{1.18}
  \begin{tabularx}{\textwidth}{@{}L{2.25cm}L{3.1cm}L{2.35cm}L{2.55cm}L{2.3cm}Y@{}}
    \toprule
    \textbf{Task} & \textbf{Criterion (Timing Scope)} & \textbf{AdamW} & \textbf{Muon Family} & \textbf{LAMB} & \textbf{SignSGD} \\
    \midrule
    Qwen3-0.6B & Iso-time 7.28\,h last-100 loss $\downarrow$ & 3.722450 & \textbf{3.222010} (Dist.\ Muon) & 3.292888 & 3.500701 \\
    Qwen2 MoE & Val Loss $\le 2.90$ (pure iter.) & \textbf{12,730.74\,s (100.00)} & 13,743.43\,s (92.63) & 17,131.15\,s (74.31) & Not reached (0.00) \\
    CodeParrot-small & 27,436-step full val loss $\downarrow$ & \textbf{1.086754} (PPL 2.9646) & 1.143065 (PPL 3.1364) & 1.191024 (PPL 3.2905) & 1.417170 (PPL 4.1254) \\
    Stable Diffusion v2 & $\text{FID}\le 90$ \& $\text{CLIP}\ge 0.15$ (joint) & 9,649.15\,s (64.58) & \textbf{6,231.27\,s (100.00)} & Not converged (0.00) & 8,004.88\,s (77.84) \\
    Qwen2-VL-2B & 100k-step 3-seed val CE $\downarrow$ & \textbf{7.058196} $\pm$ 0.0601 & 7.157947 $\pm$ 0.0074 & 7.419474 $\pm$ 0.0059 & 11.029497 $\pm$ 0.0534 \\
    \midrule
    \multicolumn{2}{@{}l}{\textbf{Track Mean (2 pure-train target tasks)}} & 82.29 & \textbf{96.32} & 37.16 & 38.92 \\
    \bottomrule
  \end{tabularx}
  \begin{tablenotes}
    \footnotesize
    \item Notes: Bold indicates the best entry per row. The 2-task mean uses Eq.~\eqref{eq:avg_score} across Qwen2 MoE and Stable Diffusion v2; on Stable Diffusion v2, LAMB showed no convergence trend over the first 1,000 steps and was stopped early (scored 0.00). Qwen3-0.6B, CodeParrot-small, and Qwen2-VL-2B use Fixed-Budget evaluation and compare endpoint quality directly.
  \end{tablenotes}
\end{table}

Two broad patterns emerge from the dual-track leaderboards: \textbf{(1) Adaptive optimizers generally reach thresholds sooner in the Classical Model Track.} Across the five scope-matched pure-training tasks (ResNet-50, ViT-B/32, Conformer ASR, GCN, and Matbench formation energy), AdamW and NAdamW attain mean relative time scores of 96.94 and 73.52 (with NAdamW scoring 0.00 on GCN after failing to reach the target in 100 epochs), well ahead of SGDM (27.59) and NAG (27.06). On ViT-B/32, AdamW and NAdamW cross 65.19\% around epochs 102 (55,100\,s) and 119 (68,700\,s), reaching approximately 76.0\% and 74.9\% at epoch 300 while SGDM/NAG remain near 59.3\% after 500 epochs. Adaptive methods also run faster and achieve lower error in WMT18 translation (4.66\,h vs.\ 4.62\,h; relative scores 99.14 vs.\ 100.00) and Conformer ASR (81,600.05\,s vs.\ 93,600.14\,s at $\text{WER}\le 5.00\%$, with best-checkpoint test WERs of 4.4593\% for NAdamW and 4.7167\% for AdamW---114 fewer word errors for NAdamW---while NAG and SGDM stall at 7.9072\% and 8.5168\%). \textbf{(2) Muon and AdamW exhibit complementary strengths in the Foundation Model Track.} Across the two Time-to-Target tasks (Qwen2 MoE and Stable Diffusion v2), the Muon family averages 96.32 compared with 82.29 for AdamW, 38.92 for SignSGD, and 37.16 for LAMB (with LAMB scoring 0.00 on SD v2). Across the fixed-budget tasks, distributed Muon leads Qwen3-0.6B (3.222010 over the trailing 100 steps at 7.28\,h), while AdamW achieves the lowest full validation loss on CodeParrot-small (1.086754), lowest final validation cross-entropy on Qwen2-VL-2B (7.058196), and shortest time to 2.90 loss on Qwen2 MoE (12,730.74\,s). On CodeParrot-small, all four optimizers complete 27,436 steps in 24.01--24.42 hours, with SignSGD recording the lowest peak HBM footprint (18.50\,GiB). Below we analyze evaluation-condition reversals, step-vs.-wall-time tradeoffs, and stability in detail.

\subsection{Empirical Finding 1: Criterion-Induced Ranking Reversals}
\label{sec:finding_reversal}

\begin{figure}[!htbp]
  \centering
  \includegraphics[width=0.99\textwidth]{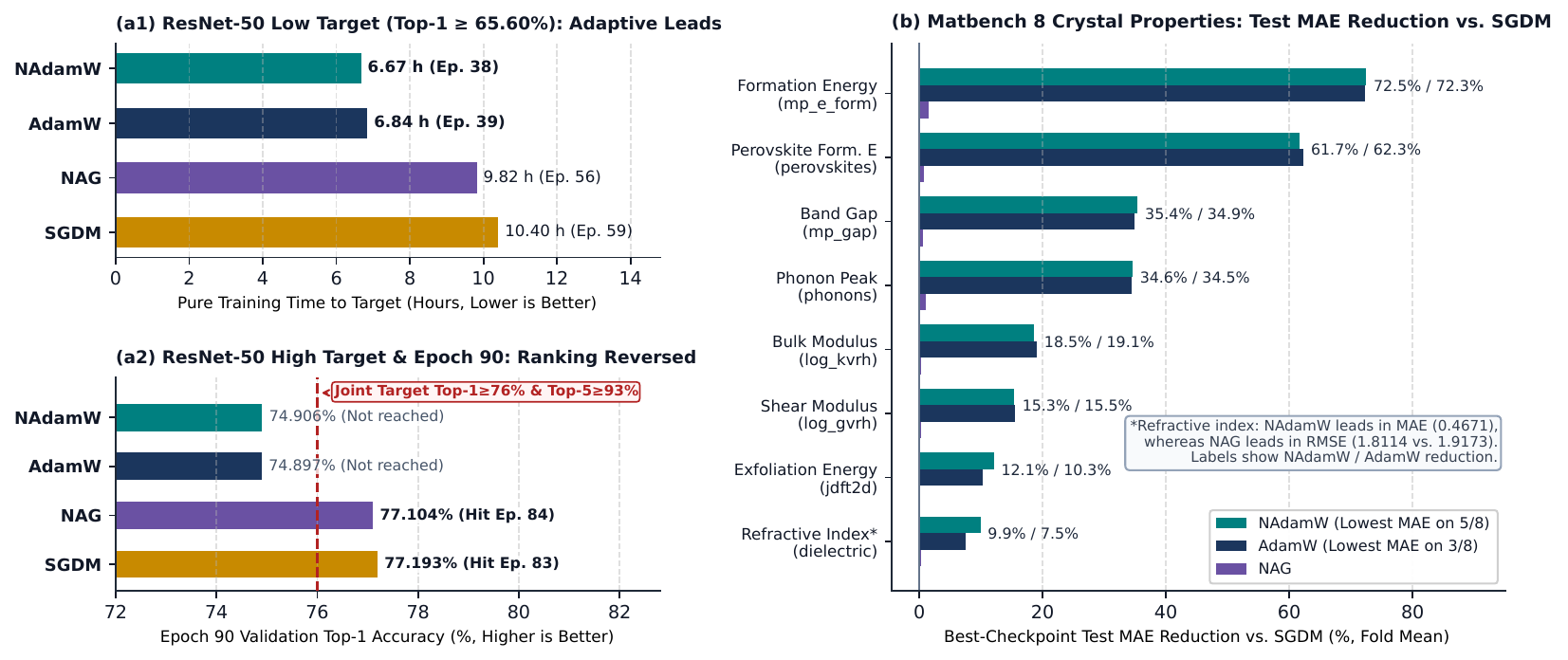}
  \caption{Evaluation-criterion ranking reversals and multi-task materials error reductions. (a1--a2) On ImageNet-1K ResNet-50, shifting from the low baseline target (Top-1 $\ge 65.60\%$) to the high joint target (Top-1 $\ge 76\%$ and Top-5 $\ge 93\%$) and epoch-90 accuracy reverses the top two from NAdamW/AdamW to SGDM/NAG; (b) best-validation-checkpoint test MAE reductions relative to SGDM across all 8 Matbench properties under a fixed 50-epoch budget, where adaptive optimizers lead by 7.5\%--72.5\%, while NAG yields the lowest RMSE on dielectric refractive index.}
  \label{fig:reversals}
\end{figure}

A central empirical observation in TABS is that \textbf{optimizer rankings depend strongly on the choice of quality threshold, evaluation budget, and metric} (summarized in Figure~\ref{fig:reversals} and Table~\ref{tab:reversals}).

\paragraph{1. Dual-threshold and endpoint reversal on ResNet-50 (Figure~\ref{fig:reversals}a).}
During 90-epoch ResNet-50 training on ImageNet-1K, adaptive optimizers accelerate early-stage accuracy gains whereas non-adaptive momentum methods attain higher late-epoch accuracy:
\begin{itemize}
  \item At the low baseline target ($\text{Top-1}\ge 65.60\%$), NAdamW qualifies first at epoch 38 (66.319\%, 24,022.12\,s pure training time, score 100.00), followed by AdamW at epoch 39 (24,628.09\,s, score 97.54), whereas NAG and SGDM reach the target at epochs 56 (35,351.47\,s) and 59 (37,446.07\,s).
  \item Raising the bar to the high joint threshold ($\text{Top-1}\ge 76\%$ and $\text{Top-5}\ge 93\%$) completely reverses the ranking: SGDM and NAG cross the joint target at epochs 83 (52,854.43\,s) and 84 (53,066.02\,s), finishing epoch 90 at 77.193\% and 77.104\% Top-1 accuracy; NAdamW and AdamW flatten late in training, ending epoch 90 at 74.906\% (Top-5: 92.030\%) and 74.897\% (Top-5: 92.190\%) without meeting the joint target.
\end{itemize}

\paragraph{2. Misalignment between time-to-target, epoch runtime, and test generalization error.}
Similar divergences appear across several other workloads (Table~\ref{tab:reversals}). Across all 8 Matbench crystal tasks (50-epoch budget), AdamW and NAdamW reduce test MAE by 7.5\%--72.5\% relative to SGDM (Figure~\ref{fig:reversals}b). On formation energy, AdamW exhibits a shorter median pure training time to validation $\text{MAE}\le 0.10$\,eV/atom (74.1\,s vs.\ 84.8\,s for NAdamW, both at median epoch 5), yet NAdamW achieves a lower best-checkpoint test MAE (0.0331 vs.\ 0.0333\,eV/atom), and SGDM finishes the full 50 epochs in the shortest total process time (775.0\,s vs.\ 855.6\,s for AdamW) despite much higher error (0.1202\,eV/atom). On \texttt{dielectric} refractive index prediction, NAdamW achieves the lowest MAE (0.4671), whereas NAG achieves the lowest RMSE (1.8114 vs.\ 1.9173). Likewise, at the final evaluation of Conformer ASR, AdamW records a lower normalized test CTC loss (0.148761 vs.\ 0.150840), while NAdamW yields a 0.1987 percentage-point lower downstream test WER (88 fewer word errors).

\begin{table}[!htbp]
  \centering
  \caption{Representative optimizer ranking divergences across evaluation criteria in TABS}
  \label{tab:reversals}
  \small
  \setlength{\tabcolsep}{4pt}
  \renewcommand{\arraystretch}{1.15}
  \begin{tabularx}{\textwidth}{@{}L{2.55cm}L{5.8cm}Y@{}}
    \toprule
    \textbf{Benchmark Task} & \textbf{Criterion A \& Leading Optimizer} & \textbf{Criterion B \& Leading Optimizer} \\
    \midrule
    ResNet-50 & Time to Top-1 $\ge 65.60\%$: NAdamW leads (Ep.\ 38 / 24,022\,s) & Top-1 $\ge 76\%$ \& Top-5 $\ge 93\%$: only SGDM (Ep.\ 83) and NAG (Ep.\ 84) qualify \\
    Conformer ASR & Final test CTC loss: AdamW slightly lower (0.1488 vs.\ 0.1508) & test-clean WER: NAdamW lower (final 4.5361\% vs.\ 4.7348\%; best ckpt 4.4593\% vs.\ 4.7167\%) \\
    Matbench Form.\ E & Time to Val $\text{MAE}\le 0.10$: AdamW fastest (74.1\,s); 50-ep.\ process time: SGDM shortest (775.0\,s) & Best-checkpoint test MAE: NAdamW lowest (0.0331 vs.\ SGDM 0.1202\,eV/atom) \\
    Matbench Dielectric & Test MAE: NAdamW lowest (0.4671) & Test RMSE: NAG lowest (1.8114 vs.\ NAdamW 1.9173) \\
    Qwen2 MoE & Cumulative time to Val Loss $\le 2.90$: AdamW fastest (12,730.74\,s at 3,000 steps) & Steps to $\le 2.90$ \& 4,769-step loss: Muon leads (2,500 steps; final 2.7484) \\
    \bottomrule
  \end{tabularx}
\end{table}

\subsection{Empirical Finding 2: Step Efficiency vs.\ Per-Step Wall-Time Tradeoff}
\label{sec:finding_tradeoff}

In foundation-model pretraining, matrix orthogonalization and trust-region normalization can reduce the number of update steps needed to reach a target loss, at the expense of extra kernel compute or collective communication per step. TABS observes both outcomes of this tradeoff across \textbf{Qwen2 MoE} and \textbf{Stable Diffusion v2} (Figure~\ref{fig:tradeoff}):

\begin{figure}[tbp]
  \centering
  \includegraphics[width=0.99\textwidth]{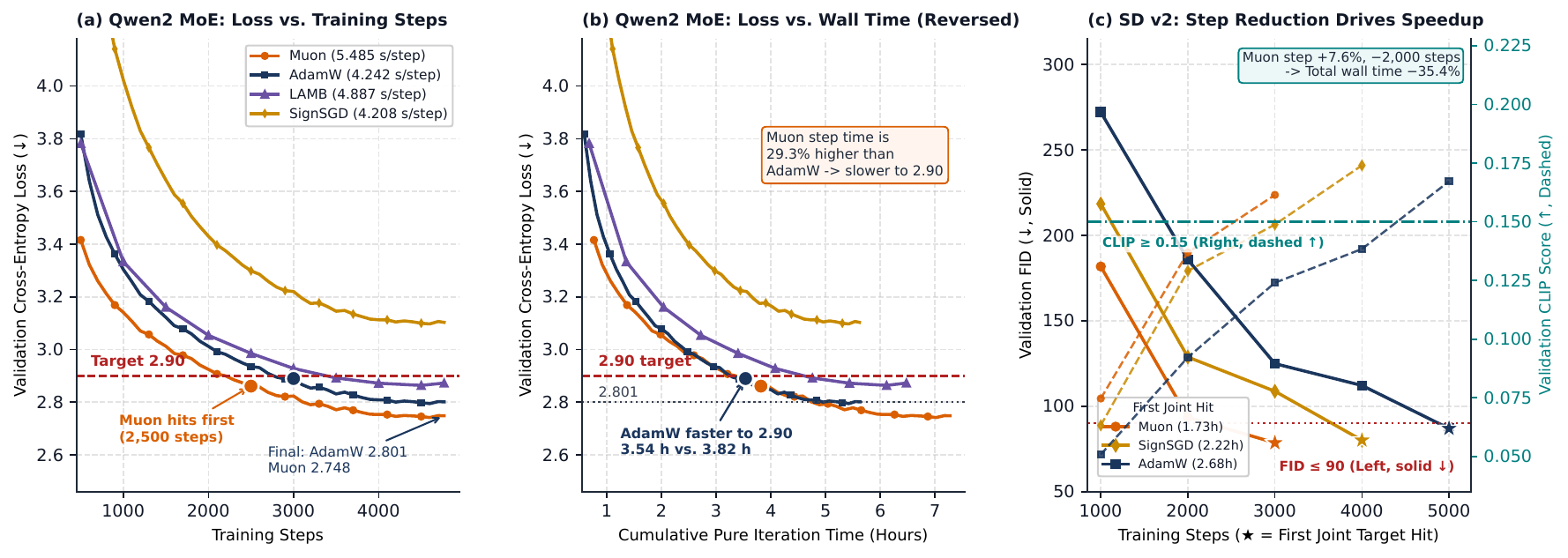}
  \caption{Sample efficiency vs.\ per-step wall-time tradeoff in the Foundation Model Track. (a--b) On 64-NPU Qwen2 MoE 7B-A1.5B, Muon (5.485\,s/step) crosses validation loss 2.90 at step 2,500 and ends step 4,769 at 2.748 (vs.\ AdamW 2.801); however, because its step time is 29.30\% higher than AdamW (4.242\,s/step), AdamW reaches 2.90 sooner in wall time (1,012.68\,s faster); (c) on 8-NPU Stable Diffusion v2, Muon incurs only a 7.6\% per-step overhead while saving 2,000 steps to jointly satisfy $\text{FID}\le 90$ and $\text{CLIP}\ge 0.15$, cutting wall time by 35.4\%.}
  \label{fig:tradeoff}
\end{figure}

\begin{itemize}
  \item \textbf{Qwen2 MoE (64 NPUs): Fewer steps to target, higher wall-clock time.} Over 4,769 steps ($\sim$10.001B tokens) on 8 nodes / 64 NPUs (TP=2/EP=4/DP=32), Muon and AdamW cross validation loss 2.90 at step 2,500 (2.860840) and step 3,000 (2.889711), respectively. Because distributed Muon splits QKV projections and runs 5-step Newton--Schulz orthogonalization under duplicated tensor parallelism, its mean step latency is 5.485\,s (382.4k tokens/s), 29.30\% slower than AdamW at 4.242\,s (494.4k tokens/s). Evaluated at common 500-step checkpoints, AdamW reaches 2.90 in 12,730.74\,s (3.54\,h) vs.\ 13,743.43\,s (3.82\,h) for Muon---a 1,012.68\,s advantage for AdamW. When tightening the threshold to 2.801097, Muon (step 3,500, 19,241.91\,s) and AdamW (step 4,500, 19,103.15\,s) nearly tie (0.72 relative score points apart), while LAMB fails to reach 2.801097 within 4,769 steps. At the 4,769-step endpoint, Muon attains the lowest validation loss (2.748448, PPL 15.6184) ahead of AdamW (2.801097), LAMB (2.872576), and SignSGD (3.102854).
  \item \textbf{Stable Diffusion v2 (8 NPUs): Step reduction outweighs per-step overhead.} Training the 865M-parameter U-Net, Muon adds 7.6\% per-step time relative to AdamW (2.077 vs.\ 1.930\,s/step) but reaches both $\text{FID}\le 90$ (78.5982) and $\text{CLIP}\ge 0.15$ (0.161434) at step 3,000, compared with step 4,000 for SignSGD (80.1081 / 0.174012) and step 5,000 for AdamW (86.9960 / 0.167182). Saving 2,000 training steps yields a 35.4\% wall-time speedup for Muon (6,231.27\,s / 1.73\,h vs.\ AdamW 9,649.15\,s / 2.68\,h), while SignSGD takes 8,004.88\,s (17.0\% faster than AdamW).
  \item \textbf{Qwen3 scaling experiments (0.6B $\to$ 1.7B $\to$ 30B-A3B).} Across dense and large MoE scaling runs (full data in Appendix Table~\ref{tab:qwen3_ext}), the same tradeoff persists: in the 7.28\,h iso-time Qwen3-0.6B run, distributed Muon executes 1,936 steps (vs.\ 1,998 for AdamW) with a trailing-100 training loss of 3.222010 (vs.\ 3.722450), and NorMuon (2.810169), Muon (2.840004), and LAMB (2.896910) cross $\le 3.0$ in the 7,000-step batch; on 64-NPU Qwen3-1.7B, MuonEcho reduces steps to training loss 2.7 from 10,993 (AdamW) to 7,804, saving $\sim$1\,h\,40\,min despite being 0.391\,s/step slower; on 48-layer 128-expert Qwen3-30B-A3B, distributed Muon matches AdamW's step time (112.113 vs.\ 112.244\,s/step) and achieves the lowest training loss at both step 2,921 (2.4295 vs.\ 2.5617) and the 84.83\,h iso-time cap (2.4417 vs.\ 2.5892).
\end{itemize}

Overall, net wall-clock gains from matrix orthogonalization depend on the ratio between step-count reduction and per-step overhead: when orthogonalization and communication overhead is high and the target threshold sits early or mid-training, AdamW remains competitive in wall-clock time.

\subsection{Empirical Finding 3: Hyperparameter Sensitivity and Multi-Seed Variance}
\label{sec:finding_stability}

\begin{figure}[!htbp]
  \centering
  \includegraphics[width=0.99\textwidth]{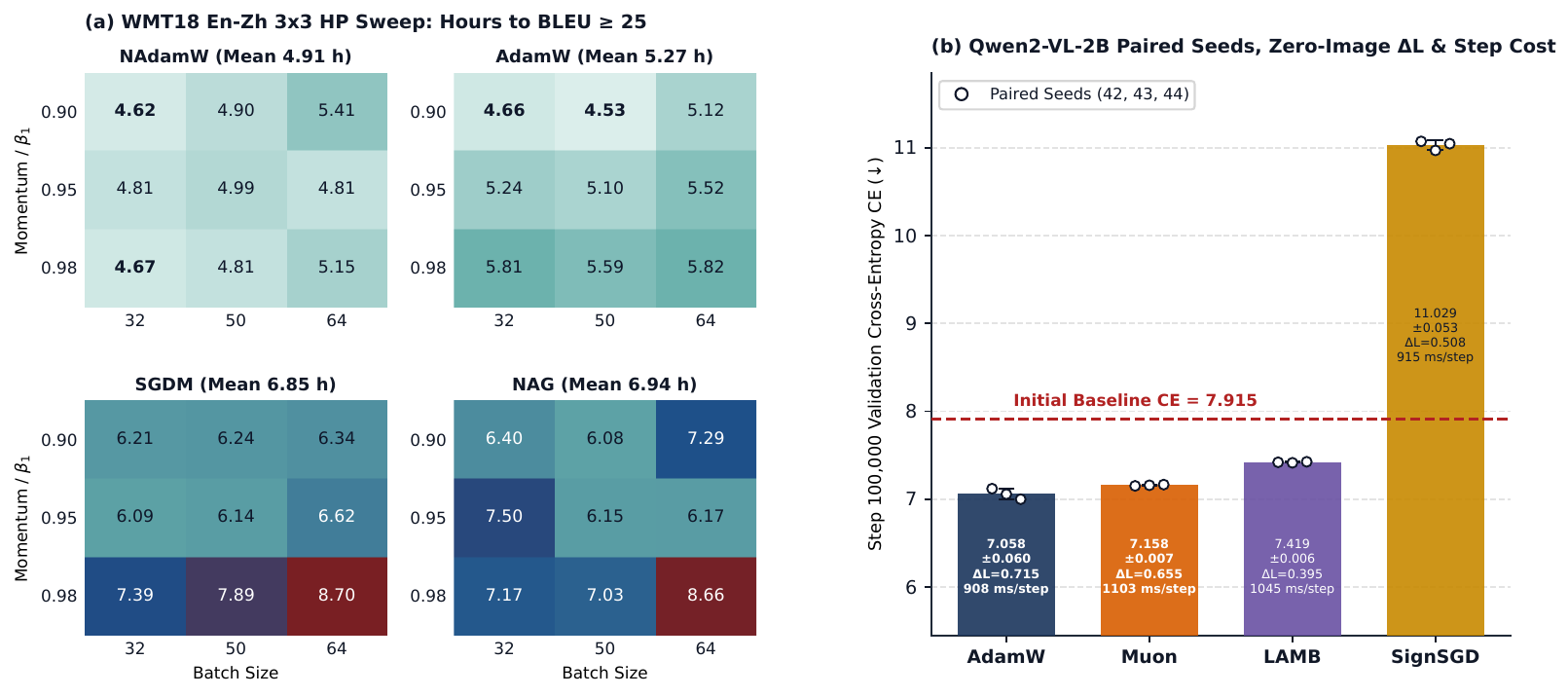}
  \caption{Hyperparameter sensitivity and multi-seed stability. (a) Hours to validation $\text{BLEU}\ge 25$ on WMT18 En-Zh across 36 configurations spanning batch size $\{32,50,64\}$ and momentum/$\beta_1 \in \{0.90,0.95,0.98\}$; NAdamW and AdamW vary smoothly across the grid, whereas SGDM and NAG slow to 8.70\,h and 8.66\,h at batch 64 and momentum 0.98; (b) Qwen2-VL-2B step-100,000 validation CE and zero-image ablation gap $\Delta L$ across three paired seeds, where Muon and LAMB exhibit lower seed SD (0.0074 and 0.0059) while SignSGD at LR $10^{-5}$ rises above the initial baseline.}
  \label{fig:stability}
\end{figure}

Beyond convergence speed under nominal settings, practical reliability depends on smoothness across hyperparameters and variance across random seeds. TABS quantifies these effects across WMT18, Matbench, and Qwen2-VL-2B (Figure~\ref{fig:stability}).

\begin{itemize}
  \item \textbf{Hyperparameter sensitivity and divergence statistics (WMT18 and Matbench).} Across the 9-cell $3\times 3$ grid on WMT18 (Figure~\ref{fig:stability}a), NAdamW ranges from 4.62 to 5.41\,h (mean 4.91\,h) and AdamW from 4.53 to 5.82\,h (mean 5.27\,h), demonstrating smooth sensitivity; by contrast, SGDM and NAG degrade sharply at batch 64 and momentum 0.98 (8.70\,h and 8.66\,h). Across all 4,800 Matbench runs (80,000 main-campaign epochs), all 1,600 unified-baseline runs complete without error (0.00\% divergence rate), whereas the 3,200 single-factor sweep runs (LR $10^{-4}$--$0.3$, batch 32--512, momentum 0--$0.99$, weight decay 0--$10^{-3}$) encounter 41 numerical divergences (1.28\%).
  \item \textbf{Multi-seed variance and alignment stability (Qwen2-VL-2B).} Figure~\ref{fig:stability}b shows Qwen2-VL-2B outcomes across three paired seeds (42, 43, 44) sharing identical sample sequences over 100,000 steps. From the shared initial validation cross-entropy of 7.914679, AdamW ($7.058196\pm 0.060100$), Muon ($7.157947\pm 0.007411$), and LAMB ($7.419474\pm 0.005877$) reduce CE by 10.82\%, 9.56\%, and 6.26\%, respectively, while the zero-image ablation gap $\Delta L$ increases from $\sim$0.00514 to 0.715260, 0.655098, and 0.394963. AdamW outperforms Muon on all three individual seeds (mean difference 0.099751), whereas Muon and LAMB exhibit cross-seed standard deviations roughly an order of magnitude smaller than AdamW (0.0074/0.0059 vs.\ 0.0601). Under momentum-free settings at base LR $10^{-5}$, SignSGD finishes at 11.029497 (above the 7.914679 initial baseline); similarly, SignSGD experiences a transient spike to training loss 8.2207 at step 3,936 on Qwen3-30B-A3B.
\end{itemize}

\subsection{Cross-Scenario Optimizer Selection Guidelines}

Synthesizing all 11 workloads across both tracks, Table~\ref{tab:selection_guide} outlines empirical optimizer selection guidelines: thresholded workloads depend on target stringency, while fixed-budget pretraining requires balancing step efficiency against cluster-specific step latency.

\begin{table}[!htbp]
  \centering
  \caption{Empirical optimizer selection guidelines across workload profiles in TABS}
  \label{tab:selection_guide}
  \small
  \setlength{\tabcolsep}{4pt}
  \renewcommand{\arraystretch}{1.15}
  \begin{tabularx}{\textwidth}{@{}L{3.5cm}L{2.7cm}L{2.3cm}Y@{}}
    \toprule
    \textbf{Workload \& Constraint} & \textbf{Primary Choice} & \textbf{Alternative} & \textbf{Empirical Basis \& Practical Notes} \\
    \midrule
    Low/moderate target; Transformer, ViT, or scientific graphs & AdamW or NAdamW & --- & Faster early convergence and smooth HP grids; NAdamW achieves lower error in ASR and Matbench \\
    High-accuracy CNN ceiling (e.g., ResNet-50 $\ge 76\%$) & SGDM & NAG & Higher late-epoch ceiling despite slower early-epoch progress \\
    Dense LLM or latent text-to-image diffusion & Muon family & AdamW / LAMB & Strong step reduction with modest step overhead (e.g., SD v2 $+7.6\%$ step time yields $-35.4\%$ total time) \\
    Large-scale MoE with high orthogonalization/comm.\ cost & Trade off AdamW vs.\ Muon by throughput & LAMB & When targets are moderate and step overhead nears 30\%, AdamW reaches target sooner in wall time \\
    Memory-constrained or multimodal alignment fine-tuning & AdamW & Muon / SignSGD & AdamW and Muon attain lower alignment CE (Muon lower seed SD); SignSGD minimizes HBM but needs tuned LR \\
    \bottomrule
  \end{tabularx}
\end{table}
\section{Open-Source Implementation and Reproducibility}
\label{sec:framework}

All code, configuration files, and experimental records for the 11 TABS workloads are publicly available on GitHub: \url{https://github.com/rd-rdm/TABS}.

\subsection{Code Organization and Execution}

The TABS repository is organized into 11 standalone workload directories (\texttt{resnet/}, \allowbreak\texttt{ImageNet-ViT/}, \allowbreak\texttt{Translation/}, \allowbreak\texttt{speech/}, \allowbreak\texttt{MPP-GNN/}, \allowbreak\texttt{material\_simulation/}, \allowbreak\texttt{qwen3\_dense/}, \allowbreak\texttt{qwen2\_moe/}, \allowbreak\texttt{codeparrot/}, \allowbreak\texttt{stable\_diffusion/}, and \texttt{vlm/}). Each directory contains its own data preprocessing scripts, model definitions, distributed launch scripts, optimizer YAML/shell configurations, and log records, supporting stacks ranging from 2-NPU PyTorch Geometric to 64-NPU MindSpeed-LLM.

Taking molecular property prediction (\texttt{MPP-GNN}) in the Classical Track as an example, after configuring CANN, PyTorch/\texttt{torch\_npu}, PyG, and the \texttt{ogbg-molpcba} dataset, an experiment on two Ascend 910C NPUs can be launched as follows:

\noindent\begin{minipage}{\linewidth}
\begin{lstlisting}[language=bash]
git clone --depth 1 https://github.com/rd-rdm/TABS.git
cd TABS/MPP-GNN
ASCEND_RT_VISIBLE_DEVICES=0,1 \
  torchrun --standalone --nproc_per_node=2 main.py \
  --cfg configs/gcn/adamW.yaml --repeat 1
\end{lstlisting}
\end{minipage}

Upon completion, the run writes \texttt{ogbg-molpcba\_result.txt} in the log directory, recording the test-set AP at the best validation checkpoint alongside per-epoch training times.

\subsection{Experimental Records and Offline Verification}

To facilitate independent verification of published records and training trajectories, TABS provides offline validation and consistency checks across long-running workloads:
\begin{itemize}
  \item \textbf{Offline result verification (\texttt{vlm/code/verify\_results.py}):} Using only the Python standard library, this script checks the completeness of the Qwen2-VL-2B logs, verifying trial counts (\texttt{trials: 12}), step counts (\texttt{steps\_per\_trial: 100000}), paired sample order across seeds (\texttt{[42, 43, 44]}), final validation loss and $\Delta L$ statistics, and SHA-256 digests of 19 source files (outputting \texttt{"ok": true} upon passing), without requiring Ascend NPUs, PyTorch, or raw datasets.
  \item \textbf{Data-split and export consistency checks (\texttt{codeparrot/}):} The code-pretraining pipeline provides verification scripts for SHA-256 cross-shard exact deduplication, repository-hash train/validation isolation, single-NPU checkpoint-resume equivalence, and validation-loss equivalence before and after distributed model export and offline reloading.
\end{itemize}

\subsection{Integrating a New Optimizer}

Evaluating a new optimizer on TABS follows four standard steps:
\begin{enumerate}
  \item \textbf{Preserve fixed task components:} Reuse the target workload's dataset splits, random seeds, initialization scheme, loss function, and numerical precision settings.
  \item \textbf{Match timing scopes and evaluation intervals:} Separate pure training time from validation overhead, log metrics at the exact workload cadence (e.g., every 2,400\,s pure training time on Conformer, every 1,000 steps on Stable Diffusion v2, every 500 steps on Qwen2 MoE), and record the first observed threshold crossing.
  \item \textbf{Report system cost and failure cases:} Alongside quality metrics and relative time scores, report mean step latency, global throughput, and peak HBM footprint, and explicitly report any non-reaching or divergent runs.
  \item \textbf{Archive environment metadata:} Record optimizer hyperparameters, CANN/PyTorch/\texttt{torch\_npu} versions, and source hashes for cross-run comparability.
\end{enumerate}
\section{Conclusion}
\label{sec:conclusion}

We introduced and open-sourced \textbf{TABS}, a dual-track training algorithm benchmark suite spanning the Classical Model Track (ResNet-50, ViT-B/32, Transformer En-Zh translation, Conformer ASR, GCN molecular property prediction, and Matbench crystal regression) and the Foundation Model Track (Qwen3 pretraining with scaling runs, Qwen2 MoE 7B-A1.5B, CodeParrot-small, Stable Diffusion v2, and Qwen2-VL-2B alignment) for a total of 11 workloads under a combined Time-to-Target and Fixed-Budget evaluation protocol. Systematic experiments across seven optimizer families on Huawei Ascend 910C NPU clusters (scaling from single-NPU jobs to 64-NPU distributed training) show that optimizer rankings depend strongly on quality thresholds and budget modes, while wall-clock speedups in distributed pretraining are governed by the tradeoff between step-count reduction and per-step compute and communication overhead. All reference implementations, configurations, and offline verification scripts are publicly released to support reproducible benchmarking.

\clearpage


\clearpage
\appendix
\section{Core Experimental Configurations and Hyperparameter Reference}
\label{app:configs}

Tables~\ref{tab:app_ord_cfg} and~\ref{tab:app_lm_cfg} summarize the shared training settings, evaluation budgets, and optimizer hyperparameters across all 11 workloads in the Classical Model Track and Foundation Model Track.

\begin{table}[!htbp]
  \centering
  \caption{Classical Model Track (6 tasks): shared training settings and optimizer hyperparameters}
  \label{tab:app_ord_cfg}
  \scriptsize
  \setlength{\tabcolsep}{4pt}
  \renewcommand{\arraystretch}{1.15}
  \begin{tabularx}{\textwidth}{@{}L{2.25cm}L{4.8cm}Y@{}}
    \toprule
    \textbf{Task} & \textbf{Shared Training \& Evaluation Settings} & \textbf{Per-Optimizer Hyperparameters} \\
    \midrule
    ResNet-50 & Batch 256, WD $10^{-5}$, 4-epoch warmup, label smoothing 0.1, 90 epochs total & SGDM / NAG: momentum $0.95$;\newline AdamW / NAdamW: $\beta=(0.98, 0.999)$, momentum 0.9 \\
    ViT-B/32 & Global batch 4,096, 40-epoch warmup, CutMix \& random erasing & AdamW / NAdamW: LR $0.006$, WD $0.05$ (300 ep.);\newline SGDM: LR $0.1$, WD $10^{-4}$; NAG: LR $0.2$, WD $10^{-4}$ (500 ep.) \\
    WMT18 En-Zh & Vocab 32k/lang, max len 60, beam 3, LR $10^{-4}$, max 20 ep.; sweep batch $\{32,50,64\}$ & Momentum or $\beta_1\in\{0.9, 0.95, 0.98\}$;\newline AdamW / NAdamW: $\beta_2=0.999$, WD $0.01$;\newline Main comparison uses batch 32, momentum/$\beta_1=0.9$ \\
    Conformer ASR & 80-dim log-Mel, global batch 256, seed 42, SpecAugment, eval every 2,400\,s pure train & NAdamW: LR $1.308\times 10^{-3}$, 9,999-step warmup cosine, $\beta=(0.9731, 0.9981)$, WD $0.1638$;\newline AdamW: LR $2.107\times 10^{-3}$, 1,999-step warmup, $\beta=(0.8231, 0.8775)$, WD $0.2759$;\newline NAG/SGDM: LR $0.02294/0.13082$, 4,999-step warmup linear (NAG mom.\ 0.9841, clip 1.0) \\
    GCN Mol.\ Pred. & 10 layers, 512 dim, global batch 512 (8$\times$64), SyncBN, seed 0, 100 epochs & AdamW: LR $5\times 10^{-4}$, WD $10^{-5}$, $\beta=(0.9, 0.999)$;\newline NAdamW: LR $10^{-3}$, WD $10^{-5}$;\newline NAG: LR $2.5$, mom.\ $0.9449$, WD $1.29\times 10^{-7}$;\newline SGDM: LR $0.5$, mom.\ $0.9$, WD $10^{-5}$ \\
    Matbench Mat. & Batch 128, peak LR $0.01$ (5\% warmup cosine to 5\%), mom./$\beta_1=0.9$, $\beta_2=0.999$, 50 ep.\ ($5\times 10$) & Unified WD $10^{-5}$ (applied to dim $\ge 2$ tensors);\newline 3,200 single-factor sweeps (LR $10^{-4}$--$0.3$, batch 32--512, mom.\ 0--$0.99$, WD 0--$10^{-3}$) \\
    \bottomrule
  \end{tabularx}
\end{table}

\begin{table}[!htbp]
  \centering
  \caption{Foundation Model Track (5 tasks): shared training settings and optimizer hyperparameters}
  \label{tab:app_lm_cfg}
  \scriptsize
  \setlength{\tabcolsep}{4pt}
  \renewcommand{\arraystretch}{1.15}
  \begin{tabularx}{\textwidth}{@{}L{2.25cm}L{4.8cm}Y@{}}
    \toprule
    \textbf{Task} & \textbf{Shared Training \& Evaluation Settings} & \textbf{Per-Optimizer Hyperparameters} \\
    \midrule
    Qwen3-0.6B & First 51 (or 103) C4 shards, seq len 2,048, global batch 1,024 seqs; 2k-step iso-time (7.28\,h) \& 7k-step batch & Peak LR (2k-step batch): Dist.\ Muon $5\times 10^{-4}$, LAMB $2\times 10^{-2}$, SignSGD $2\times 10^{-4}$, AdamW $2\times 10^{-4}$; NorMuon also tested in 7k batch \\
    Qwen2 MoE & Global batch 512, micro 4, seq len 4,096, 4,769 steps ($\sim$10.001B tokens), seed 42, WD 0.1, clip 1.0, cosine (1\% warmup) & AdamW: LR $8\times 10^{-4}$--$1.25\times 10^{-7}$, $\beta=(0.9,0.95)$;\newline Muon: same LR, mom.\ 0.95, 5 NS steps, QKV split;\newline LAMB: LR $4\times 10^{-3}$--$10^{-6}$;\newline SignSGD: LR $10^{-4}$--$2.5\times 10^{-8}$, mom.\ 0.9 \\
    CodeParrot-small & Global batch 1,024 (8$\times$8$\times$16), ctx 1,024, 27,436 steps, seed \texttt{20260906}, 275-step warmup cosine to $0.1\times$, WD 0.1, clip 1.0 & AdamW: LR $10^{-3}$--$10^{-4}$, $\beta=(0.9, 0.95)$, $\epsilon=10^{-8}$;\newline LAMB: LR $2\times 10^{-3}$--$2\times 10^{-4}$, $\epsilon=10^{-6}$;\newline Muon: LR $0.02$--$0.002$, mom.\ 0.95 (aux AdamW $5\times 10^{-4}$);\newline SignSGD: LR $2\times 10^{-4}$--$2\times 10^{-5}$, no momentum \\
    Stable Diffusion v2 & Global batch 512 (16$\times$4), FP16, 1,000-step linear warmup then constant, val every 1k steps on 30k COCO & Muon (\texttt{air\_Muon\_Adam}): peak LR $6.4\times 10^{-5}$;\newline AdamW: LR $6.4\times 10^{-5}$; SignSGD (Signum mom.\ 0.95): LR $3.2\times 10^{-5}$; LAMB: LR $6.4\times 10^{-5}$ (non-convergent in 1k steps) \\
    Qwen2-VL-2B & Image $224\times 224$, seq 2,048, global batch 64, 100k steps, base LR $10^{-5}$--$10^{-6}$ (100-step warmup cosine), WD 0.01, seeds 42/43/44 & AdamW: $\beta=(0.9,0.95)$;\newline Muon: matrix mult.\ 20, mom.\ 0.95, 5 NS steps (aux Adam);\newline LAMB: $\beta=(0.9,0.999)$, trust clip 10;\newline SignSGD: no momentum, shared base LR \\
    \bottomrule
  \end{tabularx}
\end{table}

\clearpage
\section{Extended Experiments and Multi-Task Error Summary}
\label{app:ext}

\subsection{Qwen3-1.7B and Qwen3-30B-A3B Scaling Experiments}

To evaluate cross-scale robustness under larger dense models and sparse MoE routing, Table~\ref{tab:qwen3_ext} summarizes the 64-NPU scaling runs on Qwen3-1.7B and Qwen3-30B-A3B.

\begin{table}[!htbp]
  \centering
  \caption{Summary of Qwen3-1.7B and Qwen3-30B-A3B scaling experiments on 64 Ascend 910C NPUs}
  \label{tab:qwen3_ext}
  \scriptsize
  \setlength{\tabcolsep}{3.5pt}
  \renewcommand{\arraystretch}{1.16}
  \begin{tabularx}{\textwidth}{@{}L{2.3cm}L{3.1cm}L{2.2cm}L{2.2cm}L{2.85cm}Y@{}}
    \toprule
    \textbf{Scaled Model} & \textbf{Metric \& Budget} & \textbf{AdamW} & \textbf{Muon} & \textbf{Muon Variant} & \textbf{Other Baselines} \\
    \midrule
    \multirow{2}{=}{Qwen3-1.7B\\(Batch 1, 16,213 steps)}
      & Steps/time to train loss 2.7 & 10,993 / 8.68\,h & 8,856 / 7.36\,h & \textbf{7,804 / 7.01\,h} (MuonEcho) & --- \\
      & Steps/loss at iso-time 12.81\,h & 16,213 / 2.6545 & 15,402 / 2.6194 & \textbf{14,252 / 2.5994} (MuonEcho) & --- \\
    \midrule
    Qwen3-1.7B (Batch 2) & Final val loss / s per step & 2.6498 / 2.846\,s & 2.6027 / 3.203\,s & \textbf{2.5969} / 3.380\,s (SquareReMuon v2) & SquareReMuon: 2.5975 / 3.396\,s \\
    \midrule
    \multirow{2}{=}{Qwen3-30B-A3B\\(48L, 128 experts)}
      & Step 2,921 last-100 mean & 2.561749 & \textbf{2.429472} & --- & LAMB 2.547075 / SignSGD 3.154699 \\
      & Iso-time 84.83\,h last-100 mean & 2.589228 (112.24\,s/step) & \textbf{2.441667} (112.11\,s/step) & --- & LAMB 2.547075 (103.22\,s/step) / SignSGD 3.178671 \\
    \bottomrule
  \end{tabularx}
\end{table}

\subsection{Multi-Fold and Multi-Seed Errors Across Eight Matbench Tasks}

Table~\ref{tab:matbench_all} reports mean test MAE and RMSE across 5 official folds $\times$ 10 seeds (1,600 runs total) at the best validation checkpoints for all eight Matbench v0.1 crystal property regression tasks.

\begin{table}[!htbp]
  \centering
  \caption{Mean test MAE (and test RMSE after slash) at best validation checkpoints across 8 Matbench properties}
  \label{tab:matbench_all}
  \footnotesize
  \setlength{\tabcolsep}{4pt}
  \renewcommand{\arraystretch}{1.15}
  \begin{tabularx}{\textwidth}{@{}L{3.7cm}L{2.05cm}C{2.25cm}C{2.25cm}C{2.25cm}Y@{}}
    \toprule
    \textbf{Material Property} & \textbf{Unit} & \textbf{AdamW} & \textbf{NAdamW} & \textbf{NAG} & \textbf{SGDM} \\
    \midrule
    Formation Energy (\texttt{mp\_e\_form}) & eV/atom & 0.0333 / 0.0657 & \textbf{0.0331} / \textbf{0.0655} & 0.1183 / 0.1968 & 0.1202 / 0.1999 \\
    Band Gap (\texttt{mp\_gap}) & eV & 0.3056 / 0.5696 & \textbf{0.3031} / \textbf{0.5651} & 0.4662 / 0.7411 & 0.4693 / 0.7454 \\
    Shear Modulus (\texttt{log\_gvrh}) & $\log_{10}(\text{GPa})$ & \textbf{0.0981} / \textbf{0.1405} & 0.0983 / 0.1415 & 0.1157 / 0.1590 & 0.1161 / 0.1597 \\
    Bulk Modulus (\texttt{log\_kvrh}) & $\log_{10}(\text{GPa})$ & \textbf{0.0747} / \textbf{0.1309} & 0.0752 / 0.1311 & 0.0920 / 0.1485 & 0.0923 / 0.1491 \\
    Perovskite Form.\ E & eV/unit cell & \textbf{0.0499} / \textbf{0.0768} & 0.0507 / 0.0778 & 0.1315 / 0.1719 & 0.1324 / 0.1731 \\
    Phonon Peak Freq. & $\text{cm}^{-1}$ & 84.73 / 191.79 & \textbf{84.58} / \textbf{189.47} & 127.97 / 240.15 & 129.27 / 243.41 \\
    Refractive Index (\texttt{dielectric}) & Dimensionless & 0.4794 / 1.9479 & \textbf{0.4671} / 1.9173 & 0.5171 / \textbf{1.8114} & 0.5185 / 1.8158 \\
    Exfoliation Energy (\texttt{jdft2d}) & meV/atom & 57.77 / 127.21 & \textbf{56.64} / \textbf{124.63} & 64.54 / 125.65 & 64.43 / 125.70 \\
    \bottomrule
  \end{tabularx}
  \begin{tablenotes}
    \footnotesize
    \item Notes: Cutoff radius 10\,\AA{} / 16 neighbors for formation energy and band gap; 6\,\AA{} / 12 neighbors for the remaining six tasks. Bold marks the row best for MAE and RMSE separately.
  \end{tablenotes}
\end{table}

\end{document}